\documentclass{article}

\PassOptionsToPackage{numbers,compress}{natbib}
\usepackage[dblblindworkshop,final]{neurips_2026}
\workshoptitle{RoboPAD: Post-Training Adaptation of Robot Foundation Models}
\makeatletter
\renewcommand{\@noticestring}{%
Accepted at the RoboPAD Workshop (NeurIPS 2026).\par
Code and data: \href{https://osf.io/cwb7v/overview?view_only=f4d8d9d19824428da1c0a209e4c126d4}{\texttt{osf.io/cwb7v} (view-only link)}.%
}
\makeatother
\usepackage[utf8]{inputenc}
\usepackage[T1]{fontenc}
\usepackage[hypertexnames=false]{hyperref}
\hypersetup{hidelinks,
  pdftitle={Between Policy and Controller: Post-Training Position Correction for a Frozen VLA},
  pdfsubject={Accepted workshop paper, RoboPAD, NeurIPS 2026}}
\usepackage{url}
\usepackage{booktabs}
\usepackage{amsmath,amssymb}
\usepackage{graphicx}
\usepackage{microtype}
\usepackage{xcolor}
\usepackage{multirow}
\usepackage{seqsplit}
\usepackage{float}

\newcommand{\method}{MDOB}
\newcommand{\pp}{\,pp}
\newcommand{\floor}{\textsc{Frozen policy}}

\title{Between Policy and Controller: Post-Training Position Correction
for a Frozen VLA}
\author{Hujie Wang\\
  \href{mailto:wanghujie@gmail.com}{\texttt{wanghujie@gmail.com}}}
\hypersetup{pdfauthor={Hujie Wang}}

\begin{document}
\raggedbottom
\maketitle

\begin{abstract}
A vision-language-action (VLA) policy proposes robot actions. A low-level controller turns
them into robot motion. We ask whether this interface can be improved after training without
changing the policy itself.
We freeze SmolVLA and insert a position corrector before the controller. SmolVLA outputs seven
values: requested changes in end-effector position and orientation, plus a gripper command. The
corrector changes only the three position values. It uses a calibrated one-step model to compare
the motion expected from the previous command with the motion that occurred, then makes a smooth,
bounded adjustment to the next command.
We evaluate the corrector on three simulated bowl-placement tasks from LIBERO Spatial. Both
conditions use the same frozen policy, low-gain controller, and 300 matched episodes. Success
rises from $195/300$ ($65.0\%$) without correction to $215/300$ ($71.7\%$) with correction.
The paired gain is $6.67$ percentage points (95\% bootstrap interval, $4.33$ to $9.33$), and
all ten matched groups favor the corrector. In this setting, adapting the action-controller
interface improves task completion without updating the VLA weights.
\end{abstract}

\section{Introduction}

A vision-language-action (VLA) policy does not move a robot directly. It predicts action
commands, and a low-level controller converts those commands into motion. The distinction
matters. Changes in payload,
damping, actuator response, or controller gain can therefore change what the robot does even
when the policy weights stay fixed.
Retraining the full policy for every control condition is expensive and may be infeasible
when training data or an adaptation budget are unavailable.

We test a position corrector inserted between the policy and controller. SmolVLA stays
frozen. The corrector changes only the first three values of its seven-dimensional action.
These values request motion of the robot's end
effector, meaning the gripper and wrist assembly, along the $x$, $y$, and $z$ axes. After the robot
moves, the corrector compares the position command with the motion that actually occurred.
It smooths this difference and adjusts the next position command, subject to limits that
prevent large or abrupt changes. We call this corrector the model-based disturbance observer
(\method{}). Only the command changes. The relevant test is whether the robot completes its task more often, not
whether an internal prediction error becomes small.

To create a demanding control condition, we make the controller respond more gently when the
end effector is away from its requested position. In control notation, this response strength
is the proportional feedback gain $k_p$. We reduce it from the evaluation harness default of
$150$ to $30$ and fix that choice before the reported experiment. Because the controller used
to train SmolVLA is unknown, this experiment does not measure a known train-to-deployment
shift. Ten new matched groups of trials yield a $+6.67\pp$ gain in LIBERO task success, and
every group favors the corrector. To separate the intervention from execution order, five
groups run the frozen policy first and five run \method{} first
(Section~\ref{sec:restart}).

Command-history actuator models have supported sim-to-real legged control
\citep{hwangbo2019agile}. Disturbance observers take a different approach: they estimate the
gap between commanded and observed motion, then feed that estimate back into control. A
disturbance observer must respond to real disturbances without following measurement noise
\citep{sariyildiz2021dob}. Earlier development runs also included an integral corrector
that accumulates position error and stops accumulating when its output saturates, following
standard anti-windup practice \citep{astrom2008feedback}. These controller families motivate
our design, but the final experiment compares the complete \method{} corrector only with the
uncorrected frozen policy.

Prior work handles changed dynamics at several levels. Dynamics randomization trains a
policy across simulated physics, and Rapid Motor Adaptation infers a dynamics context from
recent proprioception \citep{peng2018dynamicsrandomization,kumar2021rma}. Policy-level
methods instead add memory, latent dynamics context, or inference-time reward steering
\citep{koo2025hamlet,ball2021augwm,liu2026vls}. Work at the controller boundary is closest to
ours. The Torque Adaptation Module (TAM) learns residual torques from proprioceptive history
beneath a frozen manipulation policy \citep{son2026tam}. Bounded residual control can respond
to dynamics shifts during an episode \citep{jayasinghe2026residual}. Online Continuous
Controller Adaptation with Meta-Learned Models (OCCAM) uses learned performance models to
adapt controller parameters \citep{sanghvi2025occam}. \method{} uses three fixed
axis-calibration values. It changes normalized end-effector position commands, not torque,
and leaves the policy weights and latent representations unchanged. Its state, gate, cap,
and slew limit are explicit. We evaluate the complete system in a prospective paired study.
At the selected setting, it produces 20 net additional successes. SmolVLA is not retrained.

\section{Post-training action correction}
\label{sec:corrector-design}

\subsection{Frozen policy, tasks, and intervention}

We evaluate the released \texttt{HuggingFaceVLA/smolvla\_libero} checkpoint on LIBERO Spatial
tasks 0, 1, and 2 \citep{liu2023libero,shukor2025smolvla}, using the benchmark's simulated
seven-degree-of-freedom (7-DoF)
Franka Panda arm. The policy observes two $360\times360$ RGB views and
robot state, produces relative 7-D actions, and runs for at most 280 simulator steps. The
first three action values request changes in end-effector position, the next three request
changes in orientation, and the last controls the gripper.
Success is the environment's \texttt{check\_success()} predicate. We change only the
simulator's low-level controller and insert the corrector after the frozen policy proposes
its action. Robosuite \citep{zhu2020robosuite} and LIBERO assets are otherwise unchanged.

\begin{figure}[H]
  \centering
  \includegraphics[width=\linewidth]{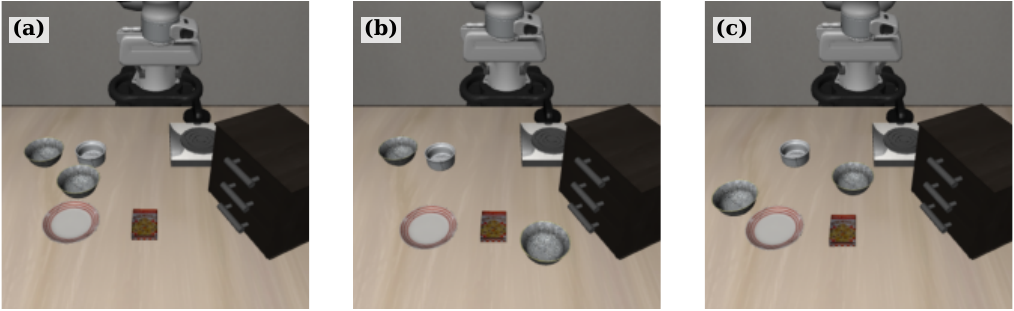}
  \caption{\textbf{The three evaluated LIBERO Spatial tasks.} A simulated Franka Panda must
  pick up the black bowl and place it on the plate. The bowl begins (a) between the plate and
  the ramekin, (b) next to the ramekin, or (c) at the center of the table. These panels show
  representative initial states from the benchmark, not experimental outcomes.}
  \label{fig:libero-tasks}
\end{figure}

All three tasks require placing a black bowl on a plate. The bowl starts (task 0) between the
plate and a ramekin, (task 1) next to the ramekin, or (task 2) at the center of the table.
We used this three-task subset during development and fixed it before the final evaluation.
Figure~\ref{fig:libero-tasks} shows representative starting views of the three tasks.
We do not train the policy on these episodes. Each rollout is one binary trial: success or
failure. Within each matched group, both conditions receive the
same 30 episode initializations, with ten for each bowl position. Across ten groups, the final
comparison therefore contains 600 binary episode outcomes, 300 per condition.
The baseline, \floor{} (corrector off), runs through the same evaluation interface with the
corrector disabled. The \method{} condition uses the same frozen policy and controller plus the
observer, activation-rate gate, correction cap, and slew limit described below. This is a
whole-system comparison of the corrector switched off and on.

Robosuite's operational-space controller converts the requested end-effector pose into joint
torques. Its proportional gain $k_p$ determines how strongly it responds to pose error: a
higher value pulls the robot more aggressively toward the request. The evaluation harness
defaults to $k_p=150$. We use the gentler setting $k_p=30$ on all six pose axes for both the
baseline and \method{}, so the only difference between conditions is whether position
correction is enabled. We selected this setting during development and kept it fixed for the
reported evaluation. Other controller parameters are listed in
Appendix~\ref{app:update-rules}.

\subsection{Calibration: connecting commands to motion}
\label{sec:calibration}

At the corrector interface, the first three environment-action components are normalized
end-effector position-change commands, while measured displacement is expressed in metres.
Calibration defines the motion response that \method{} treats as nominal. In a separate
development pass on task 0, with the corrector disabled and the default controller gain
$k_p=150$, we recorded each position command and the displacement observed on the following
step. We excluded transitions in which any measured position coordinate jumped by at least
$0.2$ m, which removes environment resets from the calibration data. We fitted the scale
vector $g$ to this reference trace and then froze it. The reported
evaluation lowers the controller gain to $k_p=30$ without refitting $g$; \method{} therefore
measures departure from the default controller's command-to-motion response.

Let $u_t\in\mathbb{R}^3$ be the recorded position command before the environment's final
action clipping, and let $\Delta p_t=p_{t+1}-p_t\in\mathbb{R}^3$ be the following measured
end-effector displacement. For each axis $j\in\{x,y,z\}$, we fit a proportional scale through
the origin:
\[
g_j=\frac{\sum_t \Delta p_{t,j}u_{t,j}}{\sum_t u_{t,j}^2}.
\]
The zero intercept encodes the assumption that a zero position command predicts zero motion.
The resulting vector $g=(g_x,g_y,g_z)$ is the average one-step response per normalized command
unit along each axis over this task-0 development trace. We use this empirical, diagonal model
as the nominal command-to-motion response below; we do not assume that it is a universal
coefficient for other tasks, controllers, or robots.

This step is a three-parameter system calibration, not policy training. It uses commands and
measured motion rather than task-success labels; no SmolVLA weights or corrector weights are
updated, and no episode from the final 600-outcome evaluation is used to estimate $g$. The
frozen scales define the expected one-step motion used by the corrector. Their fitted values
are listed with the other fixed parameters in Appendix~\ref{app:update-rules}.

\begin{figure}[H]
  \centering
  \includegraphics[width=\linewidth]{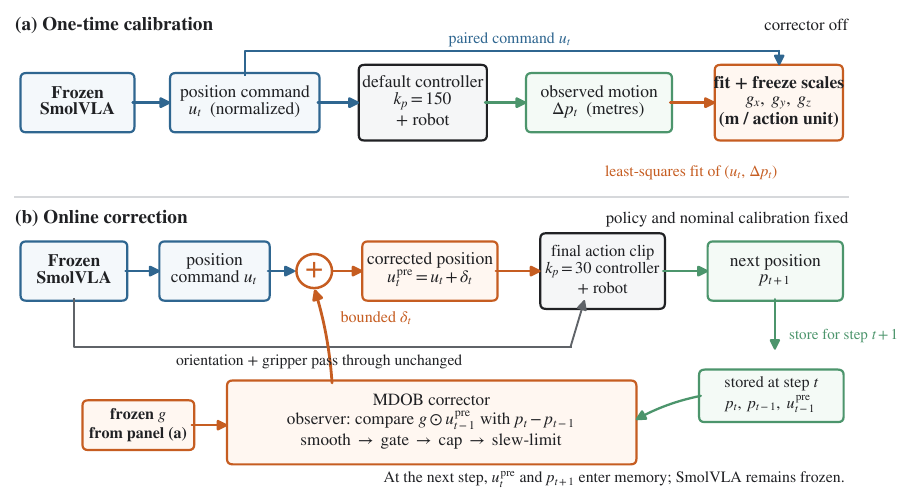}
  \caption{\textbf{Calibration and online position correction.} (a) With the corrector off
  and the default $k_p=150$ controller, a development pass supplies paired command and displacement
  samples for three per-axis scales; the fitted $g$ is then frozen. (b) At the shared
  $k_p=30$ evaluation controller, \method{} compares the motion predicted from the previous
  corrected pre-clipping command with the observed displacement. It expresses the difference
  in action units, smooths and gates it, bounds its magnitude and rate of change, and adds it
  only to the next position command. Orientation and gripper commands pass through unchanged.}
  \label{fig:mdob-method}
\end{figure}

\subsection{What the corrector observes and changes}

\label{sec:corrector}

\method{} turns the one-step motion shortfall into a correction in the same units as the
policy action. In control terms, it is a discrete-time equivalent-input disturbance observer.
Its nominal model treats the three position axes independently and uses only the preceding
step; it has no learned latent state. The complete corrector retains state only to smooth the
shortfall, adjust how often correction is active, and limit how quickly the correction
changes. Figure~\ref{fig:mdob-method} summarizes the calibration and feedback paths.

The computation is one step delayed. The corrector remembers the position command produced
at step $t-1$, observes the resulting position at step $t$, and uses that comparison to adjust
the new command $u_t$. Let $p_t\in\mathbb{R}^3$ be the measured end-effector position. Let
$\delta_{t-1}$ be the previous three-dimensional correction, initialized to zero, and let
$u^{\mathrm{pre}}_{t-1}=u_{t-1}+\delta_{t-1}$ be the previous corrected position command
before final environment clipping. Let $\bar d_{t-1}$ be the stored discrepancy from the
previous step. The corrector first computes
\begin{equation}
 \hat d_t=\frac{g\odot u^{\mathrm{pre}}_{t-1}-(p_t-p_{t-1})}{g},\qquad
 \tilde d_t=(1-\alpha)\bar d_{t-1}+\alpha\hat d_t,
 \label{eq:observer}
\end{equation}
where multiplication and division are componentwise. The term
$g\odot u^{\mathrm{pre}}_{t-1}$ is the motion predicted by the nominal model, and
$p_t-p_{t-1}$ is the motion that actually occurred. Their difference is the requested motion
that was not realized. Dividing by $g$ converts that distance back into the normalized units
of the action. For example, if $g_j$ is 10 mm per action unit, a predicted 5 mm motion
followed by an observed 3 mm motion gives $\hat d_{t,j}=0.2$ action units. A negative value
represents motion beyond the prediction. Thus, $\hat d_t$ is an equivalent input shortfall,
not an estimate of an external force or payload. The coefficient $\alpha$ controls smoothing:
larger values react faster, while smaller values average over more steps.

Equation~\ref{eq:observer} produces the provisional filtered estimate $\tilde d_t$. Normally
the stored state is $\bar d_t=\tilde d_t$. If the previous desired correction exceeded the
output cap and the update would make it still larger, an anti-windup rule instead leaks the
previous state toward zero. Appendix~\ref{app:update-rules} gives this exceptional update
exactly.

The discrepancy alone does not immediately change the action. During a short warm-up, the
corrector measures the smoothed root-mean-square magnitude of $\hat d_t$ across the three
axes. It then adjusts a threshold so the discrepancy exceeds it on roughly half of subsequent
steps. The gate therefore regulates how often correction engages; it is not a task-failure or
anomaly detector. Its authority $r_t\in[0,1]$ rises or falls gradually, avoiding an abrupt
switch. When the gate is active, the desired correction is $q_t=r_t\bar d_t$. We first cap
that target and then slew the previous correction toward it:
\begin{equation}
 z_t=\operatorname{clip}(q_t,-c,c),\qquad
 \delta_t=\delta_{t-1}+\operatorname{clip}(z_t-\delta_{t-1},-\sigma,\sigma),\qquad
 u_t^{\mathrm{pre}}=u_t+\delta_t.
 \label{eq:correction}
\end{equation}
The cap $c$ limits the size of each normalized position adjustment, while $\sigma$ limits how
much that adjustment can change in one policy step. Both clip operations act independently on
the three position axes. Orientation and gripper commands pass
through unchanged. All state is reset at the start of a rollout. The complete gate,
saturation, and reset equations are given in Appendix~\ref{app:update-rules}; all parameter
values were chosen during development and held fixed for the reported study.

\section{Does action correction improve task success?}
\label{sec:restart}

\subsection{Experimental design}

One matched group is the independent unit of the experiment. It gives both conditions the
same 30 initializations: ten episodes for each of the three tasks. We compare success within
each group and then average the ten paired differences.

Let $s=1,\ldots,10$ index the matched groups, and let
$Y_{s,a,t,e}\in\{0,1\}$ denote success. Here $a$ is either \floor{} or \method{},
$t\in\{0,1,2\}$ is the task, and $e=1,\ldots,10$ is the within-task episode index. A
group starts ten consecutive episode random-number seeds and contributes 30
outcomes per condition: ten episodes on each of the three fixed tasks.
The two conditions use the same task, initial-state index, and episode seed. For each group,
\begin{equation}
d_s=\frac{1}{30}\sum_{t=0}^{2}\sum_{e=1}^{10}
\left(Y_{s,\method,t,e}-Y_{s,\floor,t,e}\right),\qquad
\widehat\Delta=\frac{1}{10}\sum_s d_s.
\end{equation}
The ten groups begin at seeds 21000, 22000, $\ldots$, 30000. Thus each condition has
300 episodes, and the comparison has 600 binary outcomes. Within each adjacent pair of seed
groups, one group runs \floor{} first and the other runs \method{} first, yielding five
groups in each execution-order stratum. These tasks are fixed conditions; the analysis resamples
matched groups and does not treat the three tasks as a sample from a larger task population.

The reported 95\% interval is the percentile interval from 100,000 bootstrap resamples of
the ten matched groups, using random-number seed 20260827. The one-sided exact sign-flip calculation
enumerates all $2^{10}$ signs of the observed group-effect magnitudes. Interpreting that test
requires the null distribution of group effects to be symmetric around zero. A matched-episode
McNemar test provides a secondary comparison; episodes are not the independent unit in the
primary analysis. Earlier development outcomes are not pooled with this evaluation.

\subsection{Separating development from evaluation}

We chose $k_p=30$, the three tasks, and the final corrector settings during development. The
evaluation then used new random seeds, a fixed 20-run schedule, and balanced execution order.
The code, checkpoint, and software environment remained unchanged across all runs, and the
analysis used only the new evaluation episodes.

\subsection{Action correction improves success by 6.67 percentage points}

The main result is a direct comparison on the same 300 task instances. Without the
corrector, the frozen policy succeeds in 195 episodes ($65.0\%$). With the corrector, it
succeeds in 215 episodes ($71.7\%$). Thus, changing only the position commands produces 20
more successful episodes, without updating the policy weights (Table~\ref{tab:restart}).

We also ask whether this improvement is consistent across the evaluation. The experiment
contains ten matched groups, each with 30 episodes per condition. The corrector performs
better in every group. Averaging the ten within-group differences gives an improvement of
$+6.67\pp$. A bootstrap that resamples complete groups gives a 95\% interval of
$[+4.33,+9.33]\pp$. An exact sign-flip test gives $p=0.0009765625$, which means that a
same-direction pattern this strong would occur in only 1 of the 1,024 possible sign
assignments in the prespecified positive direction under the test's null model.

\begin{table}[H]
\caption{Counterbalanced evaluation at $k_p=30$. Each task contains
100 episodes per condition across ten matched groups. Task rows are descriptive. The overall
paired effect has a 95\% matched-group bootstrap interval of $[+4.33,+9.33]\pp$. Earlier
development runs are excluded.}
\label{tab:restart}
\centering
\small
\begin{tabular}{p{.43\linewidth}rrr}
\toprule
LIBERO bowl starting position & \floor & \method & Difference \\
\midrule
Between plate and ramekin & 52/100 (52.0\%) & 64/100 (64.0\%) & $+12.0\pp$ \\
Next to ramekin & 81/100 (81.0\%) & 87/100 (87.0\%) & $+6.0\pp$ \\
Center of table & 62/100 (62.0\%) & 64/100 (64.0\%) & $+2.0\pp$ \\
\midrule
Overall & 195/300 (65.0\%) & 215/300 (71.7\%) & $+6.67\pp$ \\
\bottomrule
\end{tabular}
\end{table}

The corrector does not help every individual episode. Among the matched episode pairs, 39
succeed only with \method{}, while 19 succeed only with \floor{}. This is a net gain of 20
episodes. The corresponding two-sided exact McNemar test gives $p=0.011928$. This test uses
individual episode pairs, whereas the primary sign-flip test above uses the ten matched
groups.

The gains for the three tasks are $+12.0$, $+6.0$, and $+2.0\pp$. These values describe the
three tasks we tested and should not be read as an estimate over all LIBERO tasks. The gain
is also positive in both execution orders: $+5.33\pp$ for the five groups that run
\floor{} first and $+8.00\pp$ for the five that run \method{} first. These order-specific
values are useful checks, but the study was not designed to compare them with each other.

This result concerns the selected $k_p=30$ controller setting. Appendix~\ref{app:historical}
reports earlier exploratory tests at other controller gains; those tests are not combined
with the evaluation above.

\section{Discussion}

\method{} produces 20 net additional successes, and every matched group improves. SmolVLA and
the controller are identical in both conditions. Only the corrector changes. This identifies
the action-controller interface as a useful post-training adaptation point in this setting,
but it does not tell us why any particular baseline episode failed.

Why can changing only the position command matter? At $k_p=30$, the controller responds
gently to position error. If the end effector moves less than the calibrated model predicts,
Equation~\ref{eq:observer} produces a positive shortfall on that axis. \method{} then raises
the next position command. Smoothing prevents one observation from dominating, while the
cap and slew limit prevent a large or sudden change. This is the behavior the corrector was
designed to produce, and the improvement in task success is consistent with it. The observer,
gate, cap, and slew limiter were tested as one system, so this experiment does not separate
their individual contributions.

\paragraph{Limitations.}
The experiment tests a deliberately narrow case: one simulated VLA checkpoint, one controller
gain, and three related LIBERO tasks. Both the setting and corrector were chosen during
development, so the counterbalanced study tests the selected system rather than transfer
across settings. We do not claim generalization to other policies, controllers, tasks, or
robots. LIBERO success also does not establish force, contact, or hardware safety. The whole
corrector was switched on and off, so the study cannot attribute the gain to individual
components. The controller used during SmolVLA training is unknown, so we also cannot measure
a known train-to-test controller shift. Reproduction uses the released calibration scales
because the original calibration trace was not saved.

\section{Conclusion}

A frozen policy is not a frozen robot. In our selected LIBERO setting, changing only the
three position commands raises SmolVLA's success from $65.0\%$ to $71.7\%$, with every
matched group improving and no update to the policy weights. This result points to a concrete
direction for post-training robotics: when retraining a large policy is impractical, adapt
how its actions are executed. The next step is to build correctors that remain simple,
bounded, and effective across controllers and physical robots.

\bibliographystyle{plainnat}
\bibliography{references}

\newpage
\appendix

\section{Complete corrector update}
\label{app:update-rules}

This section gives the update rules summarized in Section~\ref{sec:corrector}. The calibration
scales convert normalized action units to metres:
$g=(0.0087,0.0094,0.0085)$. The discrepancy filter uses $\alpha=0.3$. Each position
correction is capped at $c=0.42$ and may change by at most $\sigma=0.15$ per step. During
anti-windup, the stored discrepancy decays at rate $\lambda=0.02$.

The gate uses a 50-observation warm-up, and its authority changes by $1/20$ per policy step.
A change greater than $0.2$ m in any measured position coordinate is treated as an environment
reset. The operational-space controller uses damping ratio $\zeta=1$, derivative gain
$k_d=2\sqrt{k_p}\,\zeta=10.95445$, position output limit $0.05$, and orientation output
limit $0.5$. The scalar discrepancy magnitude is
$v_t=\sqrt{\frac13\sum_{j=1}^{3}\hat d_{t,j}^2}$. An observation is valid when consecutive
positions belong to the same rollout and no reset is detected. The magnitude is smoothed as
$w_t=0.9w_{t-1}+0.1v_t$, with $w_t=v_t$ on initialization. The implementation also
reinitializes this statistic when its stored value and exceedance streak are zero and the
previous gate is closed. The gate collects 50 valid values of $w_t$, initializes its threshold
to their median, and may first engage on the observation that completes this buffer.

The running scale is initialized to the mean absolute value of the 50 warm-up samples.
At each subsequent valid observation, including the observation that completes warm-up,
let $h_t=\mathbf{1}\{w_t>\theta_{t-1}\}$ be the gate decision before updating the
threshold; at initialization, $\theta_{t-1}$ denotes the just-seeded median. The running scale is
$s_t=0.98s_{t-1}+0.02|w_t|$, and the threshold update is
\begin{equation}
 \theta_t=\operatorname{clip}\!\left(
 \theta_{t-1}+0.05\max(s_t,10^{-9})
 (h_t-0.5),0,10\right).
\end{equation}
This update targets roughly 50\% gate activation; it does not use task-success labels. The
authority $r_t$ moves by $1/20$ toward one when $h_t=1$ and by $1/20$ toward zero
when $h_t=0$, clipped to $[0,1]$.

To prevent windup, let
$b_{t-1}=\mathbf{1}\{\max_j|r_{t-1}\bar d_{t-1,j}|>c+10^{-12}\}$ indicate that the previous desired
correction exceeded the cap. If $b_{t-1}=1$ and
$|\tilde d_{t,j}|>|\bar d_{t-1,j}|$, then
$\bar d_{t,j}=(1-\lambda)\bar d_{t-1,j}$ with $\lambda=0.02$; otherwise
$\bar d_{t,j}=\tilde d_{t,j}$. Each component is then clipped to $[-1,1]$ before
Equation~\ref{eq:correction} is applied.

At rollout start, $\bar d$, $\delta$, $w$, $\theta$, $s$, and $r$ are zero and the 50-sample
warm-up buffer is empty. A change greater than $0.2$ in any measured position coordinate is
treated as an environment reset and clears this state. The observer remembers the corrected
position command before the environment's final action clipping; saturation at that later
stage can therefore create a discrepancy not represented in the observer model.

\section{Earlier controller-setting experiments}
\label{app:historical}

The earlier integral comparator used the same gate, cap, slew limit, and reset rule as
the \method{} configuration in its row. It replaced $\bar d_t$ with an integral state $I_t$.
Let $a^0_{t-1,J}$ denote the policy's uncorrected three-axis position command. The comparator
computed $\hat e_t=(g\odot a^0_{t-1,J}-(p_t-p_{t-1}))/g$ and proposed
$I_t=I_{t-1}+0.05\hat e_t$. When the correction was capped, a component was frozen if this
update would push it farther in the current correction direction. Updates that unwound the
correction still passed. Each component was clipped to $[-1,1]$. Unlike \method{}, this
comparator did not low-pass $\hat e_t$ or leak a frozen component.

At $k_p=30$, three seeds and 90 paired episodes per configuration gave a $+18.9\pp$
difference at a setting chosen during development (Table~\ref{tab:historical}). A lower-cap
variant was also positive. At $k_p=20$, however, the same lower-cap corrector changed success
by only $+1.3\pp$, while raising the correction cap from $0.42$ to $0.63$ gave $-6.0\pp$.
The lower cap outperformed the higher cap by $7.33\pp$ in their direct paired comparison
(McNemar $p=0.0347$). The integral comparator performed poorly at both controller gains.

The two settings did not use the same gate. The $k_p=30$ rows used a fixed threshold of
$0.22$: the gate opened after ten consecutive steps with $w_t>0.22$, remained open for the
episode, and ramped up over 20 steps. The $k_p=20$ rows used the online activation-rate gate
defined in Section~\ref{sec:corrector-design}. In particular, the two cap-$0.42$ rows shared the
same correction cap but used different gates. Table~\ref{tab:historical} therefore compares
related corrector settings rather than repeated trials of one fixed configuration.

\begin{table}[H]
\caption{Earlier controller-setting results. Success is pooled over all tasks, episodes,
and seeds in each row. ``Fixed'' is the threshold-$0.22$ gate; ``online'' is the adaptive
activation-rate gate. The two controller gains use different gates. ``Seed SEM'' is the
standard error across independent seeds.}
\label{tab:historical}
\centering
\scriptsize
\begin{tabular}{rllrrrr}
\toprule
$k_p$ & Corrector & Gate & Seeds & Success & $\Delta$ & Seed SEM \\
\midrule
30 & \floor & n/a & 3 & 54.4\% & n/a & n/a \\
30 & \method, cap .50 & fixed & 3 & 73.3\% & $+18.9\pp$ & $2.2\pp$ \\
30 & integral, cap .50 & fixed & 3 & 12.2\% & $-42.2\pp$ & $4.8\pp$ \\
30 & \method, cap .42 & fixed & 3 & 78.9\% & $+24.4\pp$ & $6.8\pp$ \\
\midrule
20 & \floor & n/a & 5 & 53.3\% & n/a & n/a \\
20 & \method, cap .42 & online & 5 & 54.7\% & $+1.3\pp$ & $3.3\pp$ \\
20 & integral, cap .42 & online & 5 & 4.0\% & $-49.3\pp$ & $3.2\pp$ \\
20 & \method, cap .63 & online & 5 & 47.3\% & $-6.0\pp$ & $3.4\pp$ \\
\bottomrule
\end{tabular}
\end{table}

The separate four-gain study contains $4\times2\times5\times3\times10=1{,}200$ binary
outcomes: four controller gains, two corrector conditions, five seeds, three tasks, and ten episodes per
task. Its 100,000-draw paired bootstrap resamples the five seeds while keeping all results
from one seed together across conditions, tasks, and controller gains. Holm's correction is
applied to the four gain-specific tests. Five seeds are too few for a broad population claim.

We defined a consistent pattern before comparing the results. The average effect and its
interval had to lie above zero. At least three of the four gain-specific estimates had to be
nonnegative, including positive estimates at the two new gains. The criteria also required the
average to remain positive after omitting the selected $k_p=30$ setting, no adjusted evidence
of harm at any gain, and positive estimates on most tasks.

In these runs, the gate threshold remained adaptive after warm-up. We therefore use this study
to characterize the online-gated corrector rather than a fixed-threshold version.

All four gain-specific estimates are positive (Table~\ref{tab:balanced}), but the aggregate
effect is $+3.83\pp$ with interval $[-1.00,+7.83]\pp$. Excluding the previously selected
$k_p=30$ setting gives $+2.67\pp$ with $[-5.11,+8.22]\pp$. Task-specific effects are
$+11.5$, $-5.5$, and $+5.5\pp$. The data therefore do not establish improvement across
controller gains.

\begin{figure}[H]
\centering
\includegraphics[width=\linewidth]{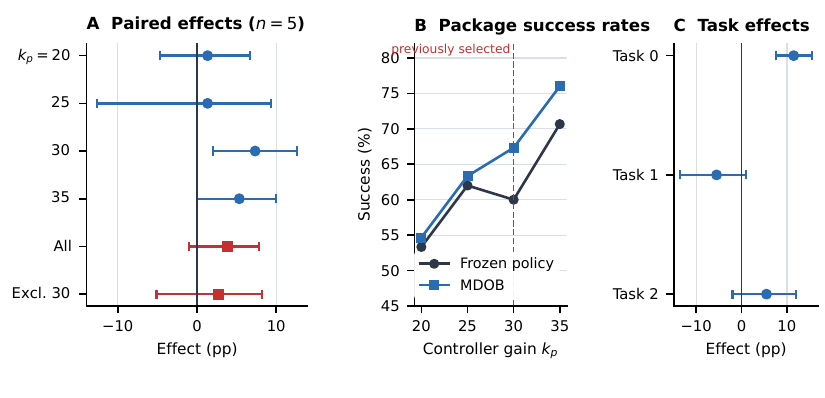}
\caption{\textbf{Earlier results across four controller gains.} One random seed is one
independent replicate ($n=5$); the two conditions remain paired within a seed. (A) Paired
effect estimates and unadjusted 95\% intervals by gain, across all gains, and after omitting
the selected $k_p=30$ setting. (B) Success for \floor{} and \method{}; the dashed marker
identifies the selected setting. (C) Task-specific effects and unadjusted 95\% intervals.
Holm-adjusted tests are in Table~\ref{tab:balanced}. The figure compares complete corrector configurations
and does not identify which component caused an effect.}
\label{fig:compliance}
\end{figure}

Figure~\ref{fig:compliance} summarizes the gain-specific and task-specific comparisons.

\begin{table}[H]
\caption{Earlier results across four controller gains. The 95\% intervals are pointwise and
unadjusted; each resamples five independent seeds while keeping the two conditions paired.
The final column gives Holm-adjusted $p$-values for four comparisons.}
\label{tab:balanced}
\centering
\small
\begin{tabular}{rrrrrr}
\toprule
$k_p$ & \floor & \method & Paired effect & 95\% interval & Holm $p$ \\
\midrule
20 & 53.3\% & 54.7\% & $+1.33\pp$ & $[-4.67,+6.67]$ & 1.0000 \\
25 & 62.0\% & 63.3\% & $+1.33\pp$ & $[-12.67,+9.33]$ & 1.0000 \\
30 & 60.0\% & 67.3\% & $+7.33\pp$ & $[+2.00,+12.67]$ & 0.0564 \\
35 & 70.7\% & 76.0\% & $+5.33\pp$ & $[0.00,+10.00]$ & 0.1013 \\
\bottomrule
\end{tabular}
\end{table}

\section{Reproducing the results}
\label{app:repro}

The code and experimental materials are available at
\url{https://osf.io/cwb7v/overview?view_only=f4d8d9d19824428da1c0a209e4c126d4}.
It contains the experiment plans, saved outcomes, analysis code, tests, tables, and figure
scripts. Its one-command replay recomputes the 600-outcome result and regenerates the tables
and figures. Re-running the simulator also requires the third-party LIBERO environment and
SmolVLA checkpoint identified in the artifact.

The counterbalanced evaluation ran sequentially on one NVIDIA RTX 3090. Its 20 runs each
contain 30 episodes and took 14.4 to 16.1 minutes. The complete schedule took 5.28 hours,
including validation between runs. The replay script recomputes the primary result from the
20 saved runs, ten per condition. The artifact records the code, checkpoint, and software
environment needed for full re-execution.

The four-gain study predates the primary experiment and is used only to document how the
controller setting was selected. The SmolVLA model card declares an Apache-2.0 license; its
weights are identified by revision but are not redistributed.

\end{document}